\documentclass[a4paper,10pt,twocolumn]{article}

\usepackage[T1]{fontenc}
\usepackage[utf8]{inputenc}
\usepackage{mathptmx}            % Times, as in the proceedings version
\usepackage[a4paper,top=2.2cm,bottom=2.5cm,left=1.9cm,right=1.9cm,columnsep=0.8cm]{geometry}
\usepackage{graphicx}
\usepackage[font=small]{caption}
\usepackage{subcaption}
\usepackage{calc}
\usepackage{amssymb}
\usepackage{amstext}
\usepackage{amsmath}
\usepackage{amsthm}
\usepackage{apalike}
\usepackage[bottom]{footmisc}
\usepackage{booktabs}
\usepackage{tikz}
\usetikzlibrary{decorations.pathreplacing,calc}
\usepackage{authblk}
\usepackage{orcidlink}
\usepackage{hyperref}
\hypersetup{hidelinks}
\usepackage{url}

\graphicspath{{./}}

\title{\textbf{From Posed Toward Spontaneous Facial Expressions: A Ground-Truth Ceiling in Emotion Recognition under HMD Occlusion}}

\author[1]{Karam Tomotaki-Dawoud$^{*}$\,\orcidlink{0009-0006-2745-8312}}
\author[1]{Birgit Nierula$^{*}$\,\orcidlink{0000-0003-2174-5872}}
\author[1]{Mert Akguel\,\orcidlink{0009-0002-0300-4421}}
\author[1]{Anna Hilsmann\,\orcidlink{0000-0002-2086-0951}}
\author[1,2]{Peter Eisert\,\orcidlink{0000-0001-8378-4805}}
\author[1]{Sebastian Bosse\,\orcidlink{0000-0002-8104-3904}}
\affil[1]{Fraunhofer Heinrich Hertz Institute (HHI), Berlin, Germany}
\affil[2]{Humboldt University of Berlin, Germany}
\affil[$^{*}$]{These authors contributed equally to this work.}
\date{\vspace{-1.2em}\footnotesize
\href{mailto:karam.tomotaki-dawoud@hhi.fraunhofer.de}{karam.tomotaki-dawoud@hhi.fraunhofer.de}, \href{mailto:birgit.nierula@hhi.fraunhofer.de}{birgit.nierula@hhi.fraunhofer.de}, \href{mailto:mert.akguel@hhi.fraunhofer.de}{mert.akguel@hhi.fraunhofer.de},\\
\href{mailto:anna.hilsmann@hhi.fraunhofer.de}{anna.hilsmann@hhi.fraunhofer.de}, \href{mailto:peter.eisert@hhi.fraunhofer.de}{peter.eisert@hhi.fraunhofer.de}, \href{mailto:sebastian.bosse@hhi.fraunhofer.de}{sebastian.bosse@hhi.fraunhofer.de}\\
}

\begin{document}

\twocolumn[
\begin{@twocolumnfalse}
\maketitle
\vspace{-1.5em}
\begin{abstract}
\noindent Facial emotion recognition (FER) in virtual reality (VR) is challenging because head-mounted displays (HMDs) occlude the upper face, which carries important emotional information. Previous research shows that multimodal fusion of lower-face video and upper-face electromyography (EMG) can overcome this challenge for \emph{posed} emotional expressions. This paper is a diagnostic study of that evaluation paradigm rather than a systems contribution: holding the model constant, we ask whether the same approach generalises to \emph{spontaneous} expressions, and whether electrodermal activity (EDA) adds discriminative value. In a within-subject study (N=20), participants re-enacted emotional faces (posed) and reacted to affective scene images (spontaneous). Our central finding is negative but informative: posed-expression recognition (F1 = 0.44) substantially outperformed spontaneous recognition, with cross-domain transfer yielding only marginal absolute improvement (F1 = 0.12 to 0.21)---still near the seven-class chance level. Analysis of participants' self-reports shows that this gap is not solely a model limitation: stimulus-intended labels systematically diverged from subjective experience, with three of seven categories collapsing onto a single undifferentiated aversive response. This ground-truth ambiguity imposes a ceiling on achievable accuracy that is independent of model architecture. Adding EDA provided no discriminative information beyond video and facial EMG. We argue that evaluation paradigms based on posed expressions may systematically overestimate real-world FER capability, and derive concrete recommendations for stimulus selection, labelling, and evaluation of spontaneous FER in VR.

\vspace{0.6em}
\noindent\textbf{Keywords:} Virtual Reality, Affective Computing, Facial EMG, Multimodal Fusion, Emotion Recognition, HMD Occlusion.
\end{abstract}

% Optional publication notice (not part of the paper text) -- uncomment if wanted:
% \begin{center}\fbox{\parbox{0.9\textwidth}{\footnotesize\centering Accepted at VISAPP 2027 (SCITEPRESS). Final version: [DOI].}}\end{center}
\vspace{1.2em}
\end{@twocolumnfalse}
]

\section{Introduction}
\label{sec:introduction}
Human social interaction relies on both verbal content and non-verbal channels such as prosody, gesture, gaze, and facial expressions, which rapidly convey emotion and intent and can outweigh spoken words~\cite{sagliano_2022}. People are often unaware of the expressions they produce during emotionally loaded interactions. A core component of communication training is therefore to make people aware of, and able to regulate, their facial expressions, which motivates tools that provide objective, real-time feedback on non-verbal emotional signals.

Virtual reality (VR) is an attractive medium for such training: it offers precise control over simulated social scenarios~\cite{sanchez2005presence}, deep immersion, and emotional responses comparable to the real world~\cite{Felnhofer2015VRemotions,tian2021emotional}. However, automated facial emotion recognition (FER) in VR is difficult because head-mounted displays (HMDs) occlude the upper face (eyebrows, periocular region, and forehead), which carries information critical for distinguishing emotions~\cite{ortmann2023facial}. This occlusion causes conventional video-based FER systems trained on full faces to fail.

A potential solution supplements visible lower-face video with physiological signals from the occluded upper face. Prior work~\cite{Nierula2026VRemotion} showed that fusing facial surface electromyography (EMG) from upper-face muscles with lower-face video improves classification of \textit{posed} expressions under HMD occlusion. The rationale follows the Facial Action Coding System (FACS)~\cite{ekman1978manual}, an anatomically-based taxonomy that decomposes facial expressions into discrete action units. Upper-face muscles in the region occluded by the HMD (such as the corrugator supercilii, frontalis, and orbicularis oculi) mediate action units critical for anger, fear, sadness, and surprise and their activity can be measured by EMG sensors integrated into the HMD.
That result, however, was obtained with posed prototypical expressions, characteristic of most FER datasets~\cite{Cohn2010ck+,NimStim_dataset} and produced by instructing participants to enact exaggerated configurations. These do not necessarily reflect the subtler, more variable expressions that arise spontaneously during genuine emotional experience. If FER systems are to be useful in real-world VR training, they must recognise spontaneous expressions---a capability that, as we show in Sec.~\ref{sec:related_work}, remains largely untested.

In this paper we test whether the lower-face video and upper-face EMG fusion developed for posed expressions~\cite{Nierula2026VRemotion} classifies spontaneous expressions induced by validated affective stimuli. Rather than proposing a new architecture, we deliberately hold the model constant to isolate one variable---\textit{posed} versus \textit{spontaneous} expressions---and thereby test the ecological validity of the posed-expression paradigm that dominates FER research; this is a diagnostic study of an evaluation paradigm, not a systems contribution. We further test whether Electrodermal Activity (EDA), an index of arousal, improves classification of affective scenes~\cite{lang1993looking,jindrova2020skin}.

Our contributions are as follows:
\begin{itemize}
    \item We present the first comparison of posed versus spontaneous emotion classification under HMD occlusion using multimodal fusion (video, facial EMG, EDA) with validated affective stimuli and participant self-report verification of induced states.
    \item We show that classification validated on posed expressions fails on spontaneous emotions (F1: 0.44\,$\rightarrow$\,0.12), with cross-domain transfer providing only marginal absolute improvement.
    \item We provide evidence that this gap reflects ground-truth ambiguity rather than model capacity: stimulus-based labels do not reliably correspond to subjective experience, with three of seven categories converging on a single anger-like region of valence-arousal space.
    \item We show that adding EDA to video and facial EMG fusion does not improve, and can degrade, classification under current feature and fusion strategies.
    \item We derive concrete recommendations for stimulus selection, labelling, and evaluation of spontaneous FER.
    \item We release the collected dataset to researchers on request.
\end{itemize}

\section{Related Work} 
\label{sec:related_work}

\paragraph{FER under HMD occlusion.}
HMDs occlude roughly 60\% of the face, including the eyes and forehead. \textit{Optical approaches} use peri-ocular infrared imaging~\cite{Hickson2019WACV}, photo-reflective sensors in the HMD foam~\cite{Murakami2019SIGGRAPH}, or generative face completion~\cite{Numan2021HMDRemoval}, but require specialised hardware or add latency. \textit{Physiological approaches} use facial EMG from electrodes in the HMD interface~\cite{Gjoreski2021Ubicomp}; commercial platforms combine multi-channel upper-face EMG with physiological sensors for expression classification~\cite{kiprijanovska2022facial} and continuous valence-arousal monitoring~\cite{Gjoreski2022SciRep}. \textit{Multimodal fusion} compensates for individual-stream limitations: late fusion of lower-face video with upper-face EMG outperforms either modality alone~\cite{indrasiri2024multimodal,Polo2025CBM}, motivating exploration of further complementary signals.

\paragraph{Basic emotions and prototypical expressions.}
FER research is dominated by the basic-emotions framework~\cite{Ekman_1992,ekman1978manual}, which holds that a small set of discrete categories (happiness, sadness, anger, fear, surprise, disgust) map to characteristic, cross-culturally recognisable facial configurations. This has shaped major benchmarks, most of which collect posed or consensus-rated expressions~\cite{shehu2025review}: CK+~\cite{Cohn2010ck+} and JAFFE~\cite{lyons_1997} provide deliberately produced prototypical images selected for intensity and rater consensus. Within this tradition, AU detection and emotion classification on unoccluded faces is implemented in tools such as OpenFace~\cite{hu2025openface}; in VR, facial-EMG classification has been evaluated on isolated single-muscle movements~\cite{kiprijanovska2022facial}, on peri-ocular infrared images with instructed expressions~\cite{Hickson2019WACV}, and in EmojiHeroVR~\cite{Ortmann2024EmojiHeroVR}, which trained participants to produce the target AU configurations its classifier detects. All of these use posed expressions for both training and evaluation.

\paragraph{Posed versus spontaneous expressions.}
We call an expression \emph{posed} when it is produced voluntarily on instruction, typically by imitating a target configuration, without requiring the corresponding feeling, and \emph{spontaneous} when it arises involuntarily from an emotional experience elicited by a stimulus or event. The two differ at several levels. Neurally, voluntary facial movement is driven mainly by cortical (pyramidal) motor pathways, whereas emotional expressions are generated by subcortical (extrapyramidal) circuits~\cite{rinn_1984}. Morphologically, spontaneous displays tend to be less intense and less prototypical~\cite{krumhuber_2021}, and felt expressions can contain components that posed ones lack, such as the orbicularis oculi contraction (AU6) that accompanies the lip-corner pull (AU12) in felt smiles~\cite{ekman_1982}. Dynamically, deliberate and spontaneous expressions differ in onset speed and amplitude~\cite{schmidt_2006}. In practice the distinction is a continuum; our spontaneous condition (induced emotion with permission to show it, Sec.~\ref{subsec:stimuli}) lies between instructed imitation and fully unmonitored behaviour.

Recent work has begun comparing posed and naturalistic expressions in VR~\cite{tare_2025} and classifying image- and video-elicited spontaneous expressions from HMD face tracking, labelled by external annotators on avatar reconstructions~\cite{domingo_ajenjo_2026}. Yet no prior study has (i) used validated affective stimuli to induce spontaneous emotions across all basic categories, (ii) combined lower-face video with upper-face EMG and EDA to classify these induced expressions, and (iii) verified the correspondence between intended and experienced emotions via self-reports. This combination is critical: without ground-truth verification, poor performance on spontaneous expressions is ambiguous between model failure, weak expression signals, and a mismatch between stimulus labels and actual experience.

\section{Dataset}
\label{sec:dataset}

We utilize and extend the synchronized multimodal VR dataset introduced in prior work~\cite{Nierula2026VRemotion},  which pairs lower-face video with upper-face EMG under HMD occlusion of posed emotional facial expressions. Whereas that work analysed only posed video and facial EMG, the present study additionally incorporates (i) naturalistic (spontaneous) emotional facial expressions and (ii) simultaneously recorded EDA signals that were collected but not previously analysed for emotion classification.
\subsection{Participants and Apparatus}

\textbf{Participants.} Twenty volunteers (10 female, mean age = 27.4 years, SD = 6.7 years) with normal or corrected-to-normal vision participated in this experiment.\footnote{All participants signed informed consent prior to their participation. The study was approved by the local ethics committee.} 

\textbf{Virtual Reality.} Stimuli were presented via a Pico Neo 3 HMD ($2296{\times}2408$ pixels per eye, 72 Hz, $\sim$98° FoV) equipped with an EmteqPRO open-face mask~\cite{EmteqLabsPaper}, which included the EMG sensors. The virtual environment was programmed in Unity3D.

\textbf{EMG.} Seven-channel facial EMG integrated in the EmteqPRO captured muscle activity from bilateral frontalis, orbicularis oculi, zygomaticus major, and central corrugator supercilii. These muscles correspond to key Facial Action Coding System (FACS) Action Units relevant for emotion expression (Table~\ref{tab:au_mapping}). The official app Emteq Open Face System provided synchronized acquisition of the facial EMG channels.

\begin{table}[t]
\centering
\caption{Facial EMG channels, corresponding FACS Primary AUs, and typical emotion associations.}
\small
\setlength{\tabcolsep}{4pt}
\begin{tabular}{@{}lll@{}}
\toprule
\textbf{Muscle} & \textbf{AU(s)} & \textbf{Seen in} \\
\midrule
Corrugator supercilii & AU4 & Anger, Sadness, Fear \\
Frontalis (medial) & AU1 & Sadness, Fear, Surprise \\
Frontalis (lateral) & AU2 & Surprise \\
Orbicularis oculi & AU6, AU7 & Happiness, Anger \\
Zygomaticus major & AU12 & Happiness \\
\bottomrule
\end{tabular}
\label{tab:au_mapping}
\end{table}

\textbf{Video.} Three synchronized industrial monochrome cameras (Sony IMX547, $2448{\times}2048$ px, 22 fps) positioned at 0° and $\pm$30° relative to the sagittal plane captured lower-face images. 

\textbf{EDA.} Skin conductance was captured via galvanic skin response sensors (Brain Products, Gilching, Germany) placed at the middle phalanx of index and middle fingers of the non-dominant hand (following standard recommendations ~\cite{boucsein2012electrodermal}) and recorded via a wireless amplifier (liveAmp, Brain Products) at a sampling rate of 500 Hz.

\paragraph{Synchronization.} All data streams were synchronized using Lab Streaming Layer (LSL)~\cite{kothe2025lab}. The three GigE cameras were triggered by a common host, and VR event markers were inserted at trial onset, ensuring precise temporal alignment across video, EMG, and EDA modalities.

\subsection{Stimuli and Procedure}
\label{subsec:stimuli}
The within-subject experiment had three parts, the first two in VR. \textbf{Part one (posed, VR):} participants re-enacted prototypical expressions from NimStim~\cite{NimStim_dataset} (35 images: 5 $\times$ 7 categories---happy, sad, angry, fearful, surprised, disgusted, neutral). Each trial: emotion label (2\,s), NimStim image to imitate (6\,s), fixation rest (20\,s $\pm$ 4\,s). \textbf{Part two (spontaneous, VR):} after a break, participants viewed 35 NAPS scene images~\cite{marchewka2014naps} from the same categories and let any emotional response show naturally. We selected, per emotion, the 5 highest-arousal images by SAM; for neutral (unrated) we used the 5 lowest-arousal images. Each trial: NAPS image (6\,s), fixation rest (20\,s $\pm$ 4\,s). \textbf{Part three (outside VR):} participants re-viewed each Part-two image on a screen and rated experienced valence and arousal on a 5-point Self-Assessment Manikin (SAM).

Images were randomised within each part. The order of parts was fixed (posed before spontaneous): pilot testing showed that participants who were not first instructed to produce expressions were minimally expressive in the spontaneous condition, so the posed task both familiarised participants with the apparatus and primed expression production. Self-reports followed recording so that participants first saw the NAPS images during recording. Two consequences follow. First, any instruction to express emotion introduces demand characteristics and awareness of being recorded, placing our spontaneous condition on a continuum between fully posed and fully unmonitored expression. Second, and importantly, both priming and recording-awareness bias \emph{toward} greater expressivity, so our spontaneous results are conservative: near-chance classification under these favourable conditions implies that fully naturalistic settings would be at least as challenging.\footnote{ The extended dataset is available to researchers on request (subject to data-protection restrictions).}

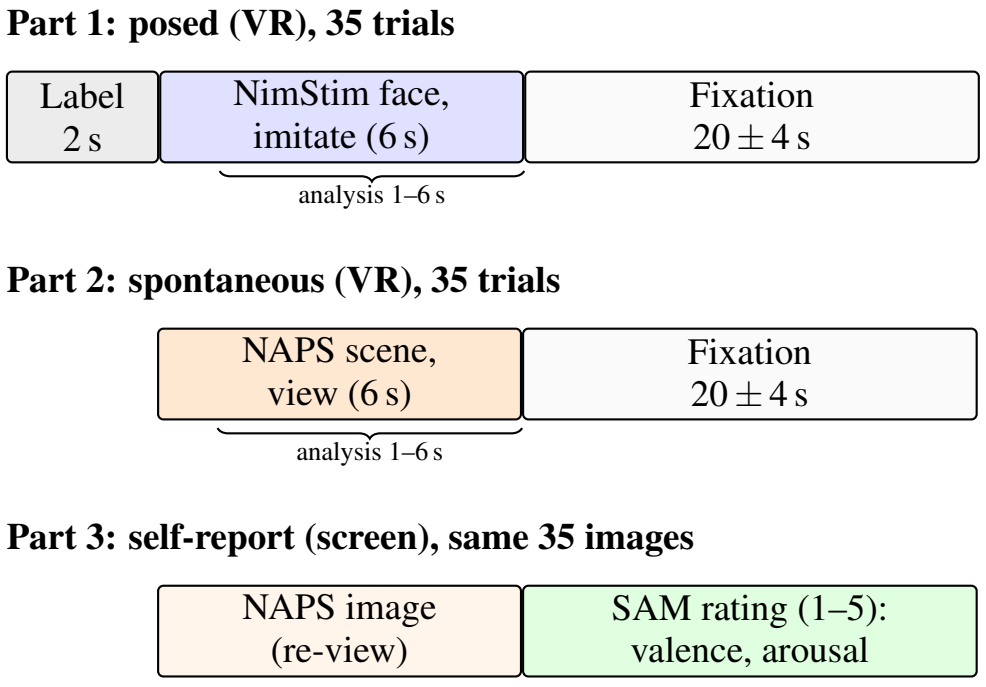
\begin{figure}[t]
\centering
\begin{tikzpicture}[x=1mm,y=1mm,
  blk/.style={draw, rounded corners=1pt, minimum height=6mm, inner sep=1pt, align=center, font=\scriptsize, anchor=west},
  lab/.style={anchor=west, font=\scriptsize\bfseries, inner sep=0pt},
  brc/.style={decorate, decoration={brace, mirror, amplitude=2pt}},
  bl/.style={font=\tiny, inner sep=1pt}]
\node[lab] at (0,37) {Part 1: posed (VR), 35 trials};
\node[blk, fill=gray!15, minimum width=10mm] (a1) at (0,31) {Label\\2\,s};
\node[blk, fill=blue!12, minimum width=24mm] (a2) at (a1.east) {NimStim face,\\imitate (6\,s)};
\node[blk, fill=gray!4, minimum width=30mm] (a3) at (a2.east) {Fixation\\20\,$\pm$\,4\,s};
\draw[brc] ($(a2.south west)+(4,-0.5)$) -- ($(a2.south east)+(0,-0.5)$) node[midway, below=1.5pt, bl] {analysis 1--6\,s};
\node[lab] at (0,20) {Part 2: spontaneous (VR), 35 trials};
\node[blk, fill=orange!18, minimum width=24mm] (b2) at (10,14) {NAPS scene,\\view (6\,s)};
\node[blk, fill=gray!4, minimum width=30mm] (b3) at (b2.east) {Fixation\\20\,$\pm$\,4\,s};
\draw[brc] ($(b2.south west)+(4,-0.5)$) -- ($(b2.south east)+(0,-0.5)$) node[midway, below=1.5pt, bl] {analysis 1--6\,s};
\node[lab] at (0,3) {Part 3: self-report (screen), same 35 images};
\node[blk, fill=orange!8, minimum width=24mm] (c1) at (10,-3) {NAPS image\\(re-view)};
\node[blk, fill=green!12, minimum width=30mm] (c2) at (c1.east) {SAM rating (1--5):\\valence, arousal};
\end{tikzpicture}
\caption{Recording protocol (blocks not to scale). Video (three cameras), facial EMG, and EDA were recorded throughout Parts~1--2; braces mark the 1--6\,s post-onset analysis window, segmented into 1\,s windows with 0.25\,s hop. Part order was fixed; images were randomised within parts.}
\label{fig:protocol}
\end{figure}

\subsection{Dataset Statistics and Data Quality}

After preprocessing and temporal alignment (Sec.~\ref {sec:method}), the dataset comprises 35,649 synchronized multimodal samples distributed approximately equally across seven emotion categories. Fig.~\ref{fig:protocol} summarises the recording protocol, and Fig.~\ref{fig:architecture} (left) illustrates the sensing setup: a lower-face camera frame under the HMD, the EMG electrode layout of the mask, and a schematic of the EDA measurement. The main practical challenges were (i) low expressivity in the spontaneous condition, observed in piloting and addressed by the fixed task order (Sec.~\ref{subsec:stimuli}); (ii) power-line interference and amplitude outliers in the EMG, handled by notch filtering and per-muscle clipping; (iii) between-participant differences in skin-conductance level, handled by per-participant z-scoring (Sec.~\ref{sec:method}).

\section{Method}
\label{sec:method}

\begin{figure*}[t]
\centering
\includegraphics[width=1\textwidth]{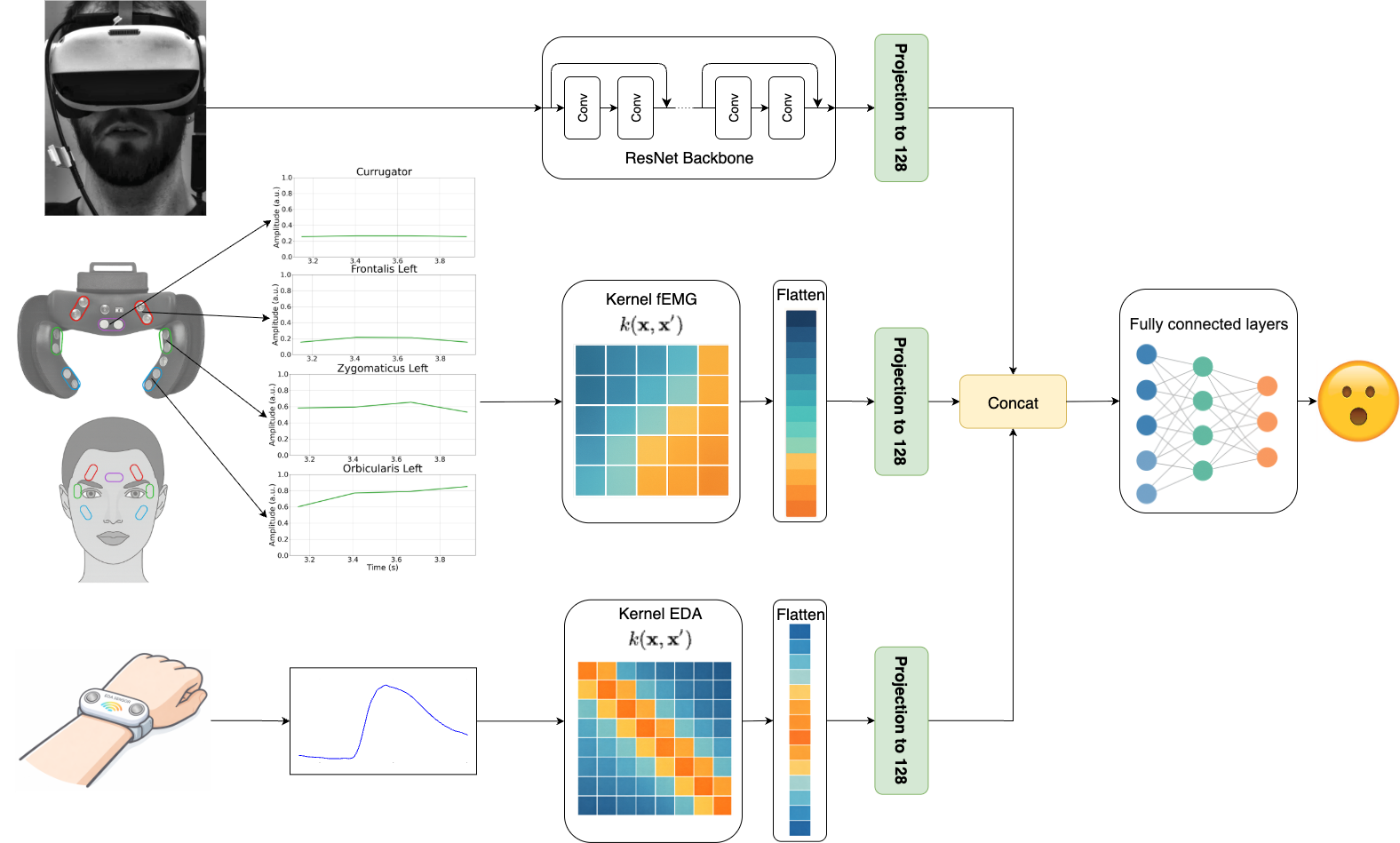}
\caption{Overview of the proposed trimodal architecture for emotion recognition under HMD occlusion. The image branch (top) processes lower-face video through a ResNet backbone. The EMG branch (middle) encodes seven-channel facial muscle activity via RBF kernel representation. The EDA branch (bottom) extracts phasic arousal features from skin conductance signals. All streams are projected to 128-D embeddings, concatenated into a 384-D fused representation, and classified through fully connected layers into seven emotion categories.}
\label{fig:architecture}
\end{figure*}

To integrate (i) lower-face video, (ii) upper-face EMG, and (iii) peripheral EDA to classify seven emotions under HMD occlusion, we use a modular trimodal late-fusion architecture (Fig.~\ref{fig:architecture}).

\subsection{Image Stream: Lower-Face Features}
Following prior work~\cite{Nierula2026VRemotion}, lower-face features are extracted with a ResNet backbone. ResNet-50 is initialised on CK+~\cite{Cohn2010ck+} with occlusion augmentation (black eye-region patches, random noise patches, and synthetic VR-headset overlays, encouraging reliance on lower-face cues); ResNet-18 uses ImageNet initialisation~\cite{ImageNet} without occlusion augmentation. For each EMG window (below) we take the temporally aligned final frame from each of the three camera views, localise landmarks with YOLO-Pose~\cite{YOLOPose}, extract a $480{\times}640$ nose-centred crop, normalise to $[0,1]$, and pass it through the backbone (truncated before the classifier) to a 2048-D vector projected to 128-D. For ResNet-50 only, CLAHE~\cite{CLAHE} is applied first, which prior work showed improves recognition by up to 10 F1 points.

We hold the architecture fixed to isolate the posed-versus-spontaneous variable; in earlier exploration on the posed task, ResNet outperformed ViT, VGG, MobileNetV3, and EfficientNet across fusion strategies and head configurations (see Sec.~\ref{sec:discussion}).

\subsection{EMG Stream: Upper-Face Muscle Activity}
Seven-channel EMG is preprocessed as follows: a zero-phase IIR notch at 50\,Hz and harmonics (to 400\,Hz) and a 100--400\,Hz band-pass; epoching from $-1$ to 6\,s around onset with baseline subtraction ($-1$ to 0\,s); per-muscle amplitude clipping at the participant-averaged maximum; full-wave rectification with 25\,ms RMS smoothing; 250\,ms non-overlapping binning; and global min-max scaling to $[0,1]$. Analysis uses 1--6\,s post-stimulus, segmented into 1.0\,s windows (0.25\,s hop). For each window we compute an RBF kernel matrix of inter-muscle correlations; the $28{\times}28$ symmetric positive semi-definite matrix is flattened (upper triangle, 784-D) and projected to 128-D.

\subsection{EDA Stream: Autonomic Arousal Features}
\label{subsec:eda_processing}
EDA is processed to extract phasic skin conductance responses: a 0.0159--5\,Hz band-pass; per-participant z-scoring; tonic/phasic decomposition via continuous decomposition analysis (CDA)~\cite{benedek2010continuous}; epoching from $-1$ to 6\,s aligned with EMG; downsampling to 100\,Hz; and global min-max scaling to $[0,1]$. The same RBF kernel feature extraction is applied to the phasic component over 1--6\,s, yielding a $100{\times}100$ matrix flattened to 10{,}000-D and projected to 128-D.

\subsection{Fusion Architecture and Training}
Modality-specific 128-D embeddings are concatenated into a 384-D representation and passed through two FC layers ($384{\to}256{\to}128$, each with BatchNorm, ReLU, Dropout 0.3) before a 7-way head; bimodal ablations fuse only the relevant embeddings. Models are trained with cross-entropy and Adam (lr $1{\times}10^{-3}$, weight decay $1{\times}10^{-4}$) for up to 30 epochs with early stopping (patience 10) on validation macro-F1, batch size 8. We use 5-fold subject-independent cross-validation (3 held-out participants per fold), a more rigorous protocol than the fixed 2-subject held-out split of prior work~\cite{Nierula2026VRemotion}.

\section{Results}
\label{sec:results}

We evaluate bimodal (Image + fEMG) and trimodal (Image + fEMG + EDA) configurations on posed (NimStim) and spontaneous (NAPS) expressions; all results are mean $\pm$ standard deviation over the 5 subject-independent folds.

\subsection{Main Classification Performance}

Table~\ref{tab:main_summary} summarises F1 across all configurations. The best model, ResNet18\,+\,fEMG on posed expressions, reached $0.44 \pm 0.04$---consistent with posed expressions producing more prototypical, exaggerated muscle activations that are easier to learn. Trained and tested on spontaneous expressions, both backbones collapsed to chance ($0.12 \pm 0.04$ and $0.14 \pm 0.03$; $\Delta=-0.32$ for ResNet18), reflecting the subtler, more heterogeneous nature of spontaneous responses. Combined training helped ResNet18 only marginally on spontaneous data ($0.21$) while keeping posed high ($0.39$); ResNet50 instead degraded under combined training ($0.20$ on posed), suggesting its larger capacity overfits or suffers interference on the heterogeneous set.

\begin{table}[t]
\centering
\caption{F1 scores across 5-fold cross-validation (mean $\pm$ SD). Posed: NimStim re-enactment; Spontaneous: NAPS-induced; Combined: both.}
\label{tab:main_summary}
\small
\setlength{\tabcolsep}{4pt}
\begin{tabular}{@{}llcc@{}}
\toprule
\textbf{Model} & \textbf{Train Set} & \textbf{Test Set} & \textbf{F1 Score} \\
\midrule
\multicolumn{4}{l}{\textit{Image + fEMG Models}} \\
\midrule
ResNet18 & Posed & Posed & $\mathbf{0.44 \pm 0.04}$ \\
ResNet18 & Posed & Spontaneous & $0.21 \pm 0.03$ \\
ResNet18 & Spontaneous & Spontaneous & $0.12 \pm 0.04$ \\
ResNet18 & Combined & Combined & $0.31 \pm 0.04$ \\
ResNet18 & Combined & Posed & $0.39 \pm 0.04$ \\
ResNet18 & Combined & Spontaneous & $0.21 \pm 0.04$ \\
\midrule
ResNet50 & Posed & Posed & $0.39 \pm 0.06$ \\
ResNet50 & Posed & Spontaneous & $0.18 \pm 0.04$ \\
ResNet50 & Spontaneous & Spontaneous & $0.14 \pm 0.03$ \\
ResNet50 & Combined & Combined & $0.18 \pm 0.06$ \\
ResNet50 & Combined & Posed & $0.20 \pm 0.10$ \\
ResNet50 & Combined & Spontaneous & $0.16 \pm 0.02$ \\
\midrule
\multicolumn{4}{l}{\textit{Image + fEMG + EDA Fusion Models}} \\
\midrule
ResNet18 & Posed & Posed & $0.31 \pm 0.03$ \\
ResNet18 & Spontaneous & Spontaneous & $0.13 \pm 0.03$ \\
ResNet50 & Posed & Posed & $0.39 \pm 0.05$ \\
ResNet50 & Spontaneous & Spontaneous & $0.15 \pm 0.03$ \\
\bottomrule
\end{tabular}%

\end{table}

To test whether performance exceeded the seven-class chance level ($1/7 \approx 0.14$), we ran one-sample $t$-tests on the 5-fold F1 scores. Models trained and tested on spontaneous expressions did not differ from chance (ResNet18: $t(4)=-1.12$, $p=.326$; ResNet50: $t(4)=0.13$, $p=.904$). In the cross-domain condition (train posed, test spontaneous), ResNet18 significantly exceeded chance ($t(4)=4.54$, $p=.010$) and ResNet50 showed a non-significant trend ($t(4)=2.58$, $p=.061$); even so, the absolute level (F1 = 0.18--0.21) is of limited practical utility.

\subsection{Cross-Domain Generalization}
Transfer from posed to spontaneous expressions degrades sharply for both backbones (ResNet18: $0.44\!\to\!0.21$, $\Delta=-0.23$; ResNet50: $0.39\!\to\!0.18$, $\Delta=-0.21$), so features learned from posed configurations transfer poorly regardless of capacity. Combined training does not raise the spontaneous ceiling ($0.21$), indicating the model primarily learns the easier posed paradigm even when exposed to both. The non-zero transfer ($0.18$--$0.21$) suggests a few features---likely AU12 (lip-corner pull) for happiness---generalise across paradigms.

\subsection{Effect of EDA Fusion}
Contrary to our hypothesis, adding EDA to the Image\,+\,fEMG model did not consistently help and sometimes hurt. For ResNet18 it dropped posed performance ($0.44\!\to\!0.31$, $\Delta=-0.13$) while leaving spontaneous unchanged ($0.12\!\to\!0.13$); for ResNet50 it was negligible (posed $0.39$ unchanged; spontaneous $0.14\!\to\!0.15$). We frame this as a \emph{conditional} negative result rather than a claim that EDA is uninformative in general. Several boundary conditions plausibly apply: EDA has slow dynamics (1--4\,s latency~\cite{boucsein2012electrodermal}) that our 1\,s windows capture poorly; as an index of sympathetic arousal it does not encode valence or discrete categories~\cite{kreibig2010autonomic,rahma_2022}, so it cannot separate emotions with similar arousal (despite being measurable in VR~\cite{tootell_2021,nierula_2025}); arousal cues may already be present in the video stream (e.g.\ flushing, muscle tension); and joint optimisation can interfere with the other branches.

\subsection{Confusion Matrix Analysis}
\label{subsec:confusion_analysis}

\begin{figure*}[t]
\centering
\includegraphics[width=0.98\textwidth]{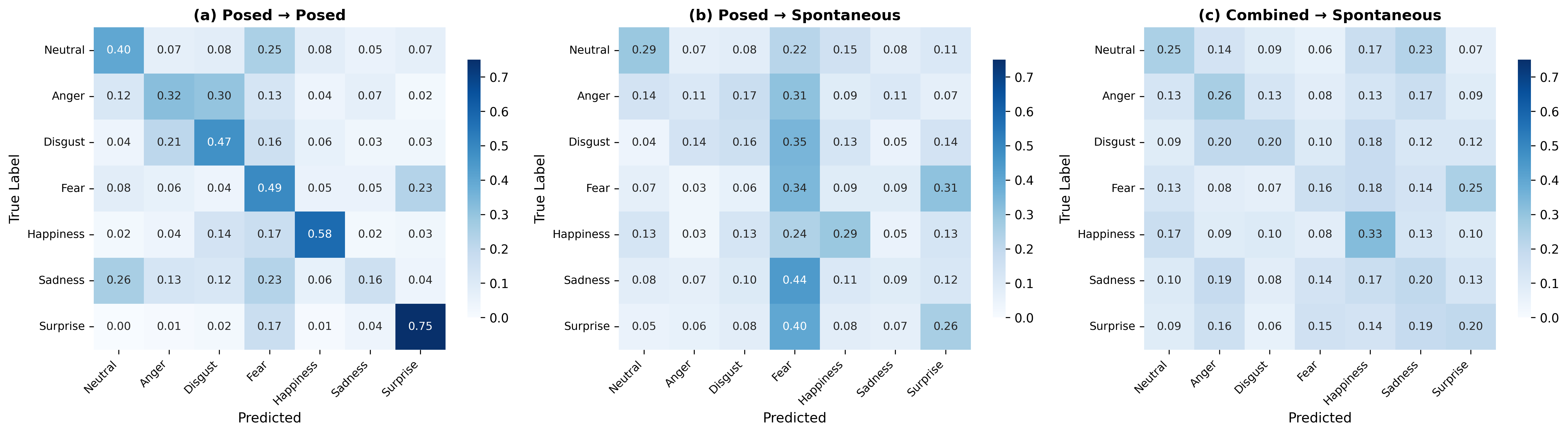}
\caption{Row-normalized confusion matrices (averaged across 5 folds) for ResNet18 + fEMG. (a) Same-domain evaluation on posed expressions shows strong diagonal structure. (b) Cross-domain evaluation reveals systematic bias toward predicting Fear. (c) Combined training redistributes but does not resolve confusion.}
\label{fig:confusion_matrices}
\end{figure*}

We examined confusion matrices (Fig.~\ref{fig:confusion_matrices}) for ResNet18\,+\,fEMG in three configurations: posed$\to$posed, posed$\to$spontaneous, and combined$\to$spontaneous; per-class recall is in Table~\ref{tab:per_class_recall}.

\begin{table}[t]
\centering
\caption{Per-class recall (\%) for ResNet18 + fEMG, per emotion \textbf{Posed$\rightarrow$Posed} (P.$\rightarrow$P.), \textbf{Posed$\rightarrow$Spontaneous} (P.$\rightarrow$Sp.), and \textbf{Combined$\rightarrow$Spontaneous} (C.$\rightarrow$Sp.).}
\label{tab:per_class_recall}
\begin{tabular}{lccc}
\toprule
\textbf{Emotion} & \textbf{P.$\rightarrow$P.} & \textbf{P.$\rightarrow$Sp.} & \textbf{C.$\rightarrow$Sp.} \\
\midrule
Neutral   & 40 & {29} & 25 \\
Anger     & 32 & {11} & 26 \\
Disgust   & 47 & {16} & 20 \\
Fear      & 49 & 34 & {16} \\
Happiness & \textbf{58} & \textbf{29} & \textbf{33} \\
Sadness   & 16 & 9 & 20 \\
Surprise  & \textbf{75} & {26} & {20} \\
\midrule
\textit{Macro Avg.} & \textit{45} & \textit{22} & \textit{23} \\
\bottomrule
\end{tabular}%

\end{table}

On posed expressions, recall is strong for Surprise (75\%) and Happiness (58\%) but weak for Sadness (16\%), with confusions following AU similarity (Fear--Surprise 23\%, shared AU1+2; Anger--Disgust 30\%, shared AU4). On spontaneous expressions the model shows a systematic bias toward predicting Fear (22--44\% of trials; 33\% on average for non-Fear emotions), plausibly because subtle, ambiguous spontaneous expressions resemble the widened-eyes/raised-brow features of posed Fear. Combined training partially mitigates this bias but does not improve accuracy (macro recall 23\% vs.\ 22\%), trading concentrated errors for distributed confusion (e.g.\ Neutral--Sadness, Surprise--Fear).

\subsection{Self-Assessment of Spontaneous Emotions}
\label{subsec:self_assessment}
\begin{figure*}[t]
\centering
\includegraphics[width=0.98\columnwidth]{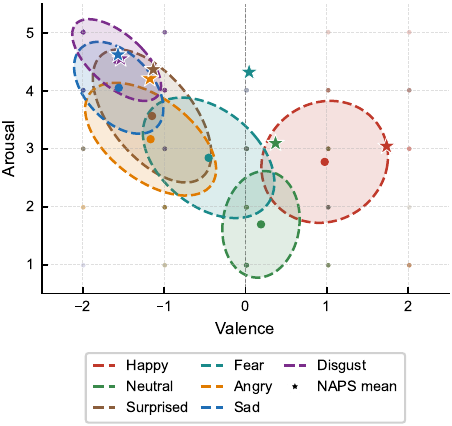}
\includegraphics[width=0.98\columnwidth]{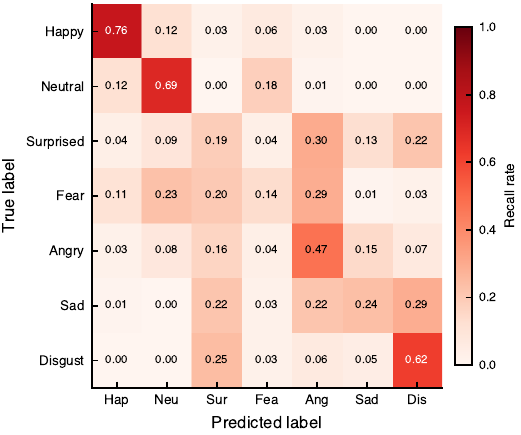}
\caption{(a) Covariance ellipses (1.0$\sigma$) of self-reported arousal-valence ratings per category; stars mark expected NAPS coordinates for the selected stimuli. Extensive overlap---especially among negative-valence emotions---indicates poor subjective differentiation. (b) Row-normalised LDA confusion matrix (10-fold CV) for classifying category from self-reported valence-arousal: Fear, Surprise, and Sadness are poorly recovered, with confusions following valence rather than discrete-emotion boundaries.}
\label{fig:selfreport}
\end{figure*}

To understand the poor spontaneous performance, we examined participants' subjective experience. After each NAPS trial they rated experienced arousal and valence on a five-point SAM scale~\cite{BRADLEY1994SAM}. We computed the Euclidean distance in valence-arousal space between each category's self-report centroid and the NAPS normative coordinates (Table~\ref{tab:distance_matrix}; Fig.~\ref{fig:selfreport}a).

\begin{table*}[t]
\centering
\caption{Euclidean distance in valence-arousal space between the NAPS normative coordinates of the selected stimuli (rows) and the centroids of participants' self-reported SAM ratings for those stimuli (columns). Diagonal entries (bold) indicate alignment between intended and felt emotion; lower is better. The per-column minimum (\underline{underlined}) is the NAPS category nearest to each felt centroid.}
\label{tab:distance_matrix}
\begin{tabular}{l|ccccccc}
\toprule
\textbf{NAPS $\backslash$ Felt} & \textbf{Anger} & \textbf{Disgust} & \textbf{Fear} & \textbf{Happy} & \textbf{Neutral} & \textbf{Sad} & \textbf{Surprised} \\
\midrule
Angry    & \underline{\textbf{0.99}} & 0.43 & 1.54 & 2.54 & 2.81 & \underline{0.41} & \underline{0.56} \\
Disgust  & 1.34 & \underline{\textbf{0.09}} & 2.02 & 3.03 & 3.29 & 0.51 & 0.96 \\
Fear     & 1.74 & 1.58 & \textbf{1.53} & 1.73 & 2.60 & 1.62 & 1.40 \\
Happy    & 3.06 & 3.56 & 2.17 & \textbf{0.78} & 2.06 & 3.43 & 2.99 \\
Neutral  & 1.69 & 2.34 & \underline{0.83} & \underline{0.65} & \underline{\textbf{1.39}} & 2.14 & 1.66 \\
Sad      & 1.41 & 0.16 & 2.09 & 3.09 & 3.37 & \textbf{0.58} & 1.04 \\
Surprised & 1.15 & 0.41 & 1.66 & 2.59 & 2.93 & 0.53 & \textbf{0.72} \\
\bottomrule
\end{tabular}%

\end{table*}

We assess ground truth with three complementary analyses: centroid alignment (where each category's felt state lies), distributional overlap (how much categories share the same region), and classifier-based separability (how well the intended category can be recovered from felt state at all).

\paragraph{Alignment.} Reading each column of Table~\ref{tab:distance_matrix} for its nearest NAPS category, only the self-reports for Anger (0.99), Disgust (0.09), and Neutral (1.39) stimuli lie closest to their own intended category. Self-reports for Sad and Surprised stimuli lie closest to the NAPS \emph{Anger} coordinates (0.41 and 0.56, vs.\ 0.58 and 0.72 to their own), so three intended categories (Anger, Sad, Surprised) converge onto one anger-like region: negative-valence, moderate-to-high-arousal stimuli produced a relatively undifferentiated aversive response. Self-reports for Fear stimuli lie closest to the NAPS \emph{Neutral} coordinates (0.83 vs.\ 1.53), and even Happy self-reports lie marginally closer to Neutral (0.65) than to Happy (0.78). Fig.~\ref{fig:selfreport}a shows that these shifts run mainly along arousal: Fear, Neutral, and Anger stimuli were felt as markedly less arousing than their norms, whereas the valence ordering of the categories was largely preserved, apart from a weaker positive valence for Happy.

\paragraph{Separability.} Covariance ellipses (Fig.~\ref{fig:selfreport}a) show near-total overlap among several categories, and an LDA on the self-reports (10-fold CV; Fig.~\ref{fig:selfreport}b) recovers Happy (76\%) and Neutral (69\%) reliably, Disgust (62\%) and Anger (47\%) moderately, but Fear (14\%), Surprise (19\%), and Sadness (24\%) barely above chance. Subjective experience therefore does not separate cleanly into the seven assumed categories. This analysis also yields a model-independent reference point: averaged over categories, recall is only about 44\%, i.e.\ even a hypothetical model that read each participant's felt valence and arousal perfectly would recover the intended label for fewer than half of the trials. The figure is indicative rather than a strict bound (LDA is linear, and discrete felt emotion may carry information beyond valence and arousal), but it shows that the label space, not the signal model, is the first bottleneck.

\paragraph{Implications.} These discrepancies create \emph{ground-truth ambiguity}: when NAPS Sad stimuli evoke felt anger, the ``correct'' label is undefined, and a classifier may be penalised for ``errors'' that correctly track the felt---not intended---emotion. The problem is not specific to VR: in the video-elicited CAS(ME)$^2$ dataset, the targeted emotion, AU-based annotations, and self-reports disagree for some recordings, e.g.\ negative expressions to happiness-inducing videos~\cite{belaiche_2019}. A coarser label space does not escape this: grouping Happy alone, Neutral with Fear (fear stimuli were felt as neutral), and the four remaining categories together, the combined$\to$spontaneous model still does not beat the $\approx 57\%$ obtained by always predicting the four-category group, whose higher per-class score ($62\%$ vs.\ $33\%$ and $30\%$) reflects prevalence rather than discrimination. The ceiling thus stems from ground-truth ambiguity rather than class granularity. Models trained on induced emotions may thus be learning categorical boundaries that do not exist in the responses (remedies in Sec.~\ref{subsec:future_directions}).

\section{Discussion}
\label{sec:discussion}

The fusion that improves posed-expression classification under HMD occlusion does not generalise to spontaneous expressions, and the failure is not primarily a modelling problem: the mismatch between stimulus-intended labels and subjective experience (Sec.~\ref{subsec:self_assessment}) caps accuracy for any approach trained on stimulus-derived labels.

\paragraph{Posed vs.\ spontaneous.} The posed advantage is consistent with the long-standing finding that posed expressions are recognised more accurately than spontaneous ones, by both human observers~\cite{zuckerman_1976,motley_1988,krumhuber_2021} and automated classifiers~\cite{dupre_2020,krumhuber_2021,cong_2025}: posed expressions are exaggerated and prototypical, yielding less variable, more decodable muscle activations. In our data the difference shows in two ways (Table~\ref{tab:per_class_recall}). First, class structure erodes unevenly: from posed to spontaneous test data, recall falls by about two thirds for Anger, Disgust, and Surprise, whereas Happiness, signalled by the camera-visible lip-corner pull (AU12), remains among the best-recognised classes. Second, predictions collapse onto Fear, as expected when low-intensity, ambiguous configurations are matched against prototypes.

\paragraph{Is the failure model-specific?} We did not re-train other architecture families on the spontaneous data, so we cannot exclude that some model would do better. Three lines of evidence nevertheless indicate that the gap is not specific to our pipeline. First, all eight configurations evaluated on spontaneous data---two backbones differing in depth and pre-training (ImageNet vs.\ CK+ with occlusion augmentation), three training sets, with and without EDA---stay between F1 = 0.12 and 0.21, and in earlier exploration on the posed task, transformer (ViT), lightweight (MobileNetV3), and other CNN families (VGG, EfficientNet) did not outperform ResNet (Sec.~\ref{sec:method}). Second, the posed-over-spontaneous advantage has been reported for human observers and for eight commercial classifiers with heterogeneous architectures~\cite{dupre_2020,krumhuber_2021}, i.e.\ it is a property of the data. Third, and most directly, the self-report analysis involves no signal model at all: perfectly decoding felt valence and arousal would recover only about 44\% of intended labels (Sec.~\ref{subsec:self_assessment}). Any model trained on stimulus-derived labels inherits this ambiguity. Conversely, changing the label rather than the model helps: labelling only the most expressive face-tracking segments by the \emph{displayed} expression, a recent HMD study~\cite{domingo_ajenjo_2026} reached one-vs-all balanced accuracies of 0.77--0.94 for happiness, surprise, sadness, disgust, and neutral, though only 0.55 for anger. Their task (displayed rather than intended or felt emotion, full-face tracking) differs from ours, but it supports the view that the label definition is the first bottleneck.

\paragraph{Facial EMG and its assumptions.} Facial EMG is an effective substitute for occluded upper-face regions in the posed setting~\cite{Nierula2026VRemotion}, but as a FACS/AU-derived measure it inherits debated assumptions: constructionist accounts question the near one-to-one mapping between AU configurations and discrete emotions, viewing affect as context-dependent and continuous~\cite{barrett_2019}. This is most relevant for spontaneous expressions, where the mapping from felt to expressed emotion is least straightforward---an open question for future work.

\paragraph{Implications for VR.} Posed-validated FER ($\sim$0.44 F1) does not reflect real-world capability (0.12--0.15 on spontaneous responses). Happiness stays relatively recognisable (AU12), so positive-emotion uses such as engagement monitoring are more feasible than separating negative emotions, e.g.\ for de-escalation training~\cite{murtinger_2024} or exposure therapy~\cite{Peperkorn_2014}, which collapse into one aversive response. EDA should be validated per task before integration.

\subsection{Limitations}
\textbf{Dataset scale.} With 20 participants the dataset is small, and cross-fold variability (SD up to 0.06 F1) reflects individual differences. The within-subject design, however, measures the posed$\to$spontaneous gap \emph{within} the same individuals, and the ground-truth ceiling (Sec.~\ref{subsec:self_assessment}) does not shrink with sample size: if participants do not distinguish the intended categories, more data under the same labelling cannot resolve the ambiguity.

\textbf{Stimulus selection.} Selecting NAPS images by highest arousal may have reduced between-class separability by clustering high-arousal images in valence-arousal space. But the ambiguity in Sec.~\ref{subsec:self_assessment} is not solely a selection artefact: self-reports diverged from intended categories in ways reflecting genuine affective overlap (e.g.\ sadness stimuli evoking anger), not mere arousal proximity. Future work should optimise stimulus selection for between-class discriminability (Sec.~\ref{subsec:future_directions}).

\textbf{Model coverage.} Only ResNet backbones and a single late-fusion head were evaluated on spontaneous data, and windows are classified independently. While the evidence above argues against a model-specific failure, a systematic benchmark across architecture families and temporal models on spontaneous data would make this conclusion definitive.

\textbf{Dimensional targets.} We evaluated categorical targets only. Regressing valence and arousal from the signals, with participants' own ratings as targets, would sidestep the stimulus-label mismatch and is the natural next experiment; since felt states departed from the norms mainly in arousal (Sec.~\ref{subsec:self_assessment}), valence is the more promising first target. Our self-reports, however, are single ratings per image on a coarse 5-point scale (35 per participant), which limits them as regression targets and motivates denser, continuous annotation.

\textbf{Ground-truth definition.} Stimulus-based labels do not reliably match subjective experience---the most consequential limitation here and, we argue, of the induced-emotion paradigm generally. Experience-based labelling has its own costs (repeated self-report may disrupt naturalistic responses; retrospective bias), and our valence-arousal probe measures discrete experience only indirectly; a per-trial discrete probe would be more direct but would add demand characteristics.

\subsection{Recommendations for Spontaneous FER}
\label{subsec:future_directions}
Our findings translate into concrete steps for building and evaluating spontaneous FER:
\begin{enumerate}
\item \textbf{Verify the induced state per trial.} Collect a brief self-report (valence, arousal, ideally a discrete label) for every stimulus and report its agreement with the intended category alongside accuracy; without it, low accuracy cannot be attributed to the model.
\item \textbf{Train on felt rather than intended labels.} Use self-reports as targets, keep only trials whose self-report agrees with the intended category, or annotate the displayed expression~\cite{domingo_ajenjo_2026}, trading sample count for label validity.
\item \textbf{Select stimuli for separability, not arousal.} Choose images that maximise between-category distance and minimise within-category spread in normative valence-arousal space, and pilot them with self-reports; diversity-aware selection methods~\cite{BatchBALD2019,BADGE2020,Feng2024,Napoli2024} offer ready-made tools.
\item \textbf{Match the label space to what is discriminable.} Target subjectively separable categories (happiness, neutral, disgust), a valence-based scheme, or continuous valence and arousal~\cite{russell1980circumplex}, rather than seven basic categories.
\item \textbf{Use posed data for pre-training, not evaluation.} Posed$\to$spontaneous transfer exceeded chance (ResNet18, $p=.010$), so posed recordings can serve as pre-training or per-user calibration before fine-tuning on a few labelled spontaneous trials; posed accuracy should not be reported as deployment performance.
\item \textbf{Model dynamics and individuals.} Spontaneous and deliberate expressions differ in their dynamics~\cite{schmidt_2006}; temporal models and personalisation suit them better than independent 1\,s windows, especially for slow EDA. Further signals, e.g.\ heart-rate variability (recorded here but not analysed), which outperformed facial expressions for video-induced states in camera-based work~\cite{belaiche_2019}, should be validated, not assumed helpful.
\item \textbf{Keep a human in the loop.} Until spontaneous FER matures, VR training systems should act only on high-confidence detections and route the rest to human verification.
\end{enumerate}

\section{Conclusion}
\label{sec:conclusion}
Under HMD occlusion, fusing lower-face video, upper-face EMG, and EDA reaches F1 = 0.44 on posed expressions but only F1 = 0.12--0.15, at chance, on \emph{spontaneous} ones; adding EDA did not help. This is not mainly a model failure: self-reports diverge systematically from the stimulus-intended emotion (fear rated like neutral, sadness and surprise like anger), so ground-truth ambiguity caps performance independent of architecture, features, or fusion. Benchmarks built on posed expressions or stimulus-derived labels can therefore overstate real-world FER capability; per-trial verification of induced states and felt-emotion labels (Sec.~\ref{subsec:future_directions}) should precede further model development.

\section*{\uppercase{Acknowledgments}}
The authors used Opus 5.5, OpenAI for proofreading and language editing of author-written text throughout the manuscript. No content was generated by AI. The authors reviewed all suggestions and take full responsibility for the final text. This research was funded by the German Ministry of Education and Research (K3VR, 13N16388), the Max Planck Society, and the Fraunhofer Society (project NeuroHum).

\bibliographystyle{apalike}
{\small
\bibliography{Vis_references}}

\end{document}